\documentclass[11pt,a4paper]{article}
\usepackage[margin=2.5cm]{geometry}
\usepackage[T1]{fontenc}
\usepackage[utf8]{inputenc}
\usepackage{lmodern}
\usepackage{graphicx}
\usepackage{booktabs}
\usepackage{longtable}
\usepackage{array}
\usepackage{amsmath}
\usepackage[authoryear,round]{natbib}
\usepackage[hidelinks]{hyperref}
\usepackage{caption}
\graphicspath{{figures/}}

\title{Benchmarking hosted and local System One models on regulated and sensitive text}
\author{Shaman Narayanasamy\\ Luxembourg Centre for Systems Biomedicine, University of Luxembourg\\[0.5ex]
{\small Correspondence: \href{mailto:shaman.narayanasamy@uni.lu}{shaman.narayanasamy@uni.lu}}\\
{\small ORCID: \href{https://orcid.org/0000-0002-5793-6235}{0000-0002-5793-6235}}}
\date{}

\begin{document}
\maketitle
\begin{abstract}
System One models (SOMs) answer a question about a piece of text with a typed answer, such as yes or no, a class label and/or a probability, in a single call. Jev, a hosted SOM by TypeSafe, was released on 15 September 2026. Subsequently, open SOMs followed within weeks, as viable options for text from regulated domains, where data often may not leave the premises. The question is whether an open SOM run locally can replace Jev on regulated and sensitive text with equivalent accuracy and performance. I compared eight SOMs on identical items with frozen questions: Jev and seven open SOMs of 0.3 billion (B) to 27B parameters, on 13 core datasets (27,740 scored items) covering tax statutes, contracts, insurance policies, privacy policies, FDA recalls, pharmacovigilance, biomedical literature, central-bank communication and prompt injection. Two open 27B SOMs matched Jev on the pooled area under the ROC curve (AUROC), with a difference of +0.001 (95\% CI -0.012 to +0.013) for Decider and -0.005 (-0.016 to +0.006) for InnerJev. The third open 27B SOM and the two open 9B SOMs trailed by 0.019 to 0.028, and the two SOMs under 1B parameters reached a mean AUROC of 0.63 and 0.69. On 323 peer-reviewed biomedical papers published after the release of every open SOM's base model, Jev and every open SOM of 9B or more reached an AUROC of 0.99 or higher, and on a further 66 papers published after the release of all eight SOMs, they ranked every yes/no pair correctly. Decision thresholds are unique from one dataset to another for any SOM. Jev was the least consistent across runs, with its yes/no labels switching on 314 of 29,738 identical repeat requests (1.06\%), while every local SOM kept its labels. Open SOMs of 9B or more repeated 46 to 98\% of the errors of Jev. Open SOMs of 9B to 27B parameters run locally are a feasible option for regulated and sensitive text, given the necessary GPU capacity.
\end{abstract}

\section{Introduction}

A System One model (SOM) answers questions about a piece of text with typed answers, in a single call. Each question is an instruction with explicit criteria for each possible answer, and the text to evaluate, called the state, is given as one string or as a set of named fields. A yes/no question returns a noul: the probability, from 0 to 1, that the answer is yes. Other question types return one of several options, such as class labels, each with a probability; the vendor calls these ``Choice questions''. The format suits decisions that are made many times over similar text, for example whether a clause forbids disclosure, whether a recall is Class I, or whether a message is a prompt injection.

Jev (TypeSafe AI) was released on 15 September 2026 and was initially reachable exclusively through the vendor's API. Evaluations and use cases of Jev have appeared rapidly, especially on social media. More interestingly, the software and AI community rapidly developed open versions of the SOM, which was followed by evaluations comparing Jev and its open counterparts both on social media and from academic efforts. Within three weeks of the release of Jev, several open SOMs followed ranging from 0.3 billion (B) to 27B parameters and are all under the Apache 2.0 licence (Table 1).

An open SOM is built in two stages: 1. a base model, such as Qwen3.8-27B, is pre-trained by its developer on a very large body of general text, 2. a vendor of the SOM fine-tunes this base model on its own, much smaller collection of example questions with known answers, from a few thousand to a few hundred thousand. A SOM does not generate its answer as text. Instead, the probability of each answer option is read from the scores that the base model assigns to the options, in a single pass \citep{geuter_releasing_2026}. This works even without fine-tuning, e.g. Gemma 4 31B scored 79.6 against 80.1 for Jev, on a score from 0 to 100 that combines accuracy and calibration \citep{geuter_releasing_2026}. The base model is often a Qwen or Gemma model \citep{geuter_releasing_2026}, whereas the smallest open SOMs, under 1B parameters, are built on encoders, i.e. small models that read text but do not generate it \citep{fastino_gliner25-decide_2026,nandakishore_laya_2026}. For fine-tuning, the example questions are mostly taken from public labelled datasets. In addition, some vendors use distillation, i.e. a larger large language model (LLM, the teacher) answers part of the example questions, and the SOM is trained to reproduce the probabilities of the teacher in addition to, or instead of, the known answers. For example, \citet{geuter_releasing_2026} had 50,137 of their 417,825 example questions answered by two teacher models, and SynACK Decide about 34,000 of 106,905 by Kimi-K3 and Gemma 4 31B \citep{synack_synack_2026,synack_teaching_2026}. However, the benefit of distillation is not yet established, as the score of \citet{geuter_releasing_2026} did not change measurably without the teacher answers (-1.9 $\pm$ 2.2). If an evaluation item was in either body of text, the SOM may have seen its answer during training, and a high score could reflect memory rather than skill.

Open SOMs offer particularly relevant applications in regulated and sensitive domains as the material cannot be transmitted to a third-party API or infrastructure (e.g. Jev), hence favouring a local implementation. Regulated text sources include, but are not limited to tax documents, contracts, insurance claims, patient reports and supervisory correspondences. Published evaluations establish that open SOMs can reach the accuracy of Jev on general benchmarks, and that Jev does not always return the same answer across identical inputs in separate runs. To the very best of my knowledge, and at the time this work was carried out, current evaluations share two gaps: none evaluates tax statutes, insurance policies, privacy policies, regulatory recalls, drug-safety reports or central-bank text, and none explicitly evaluates items published after the SOMs were released (i.e. memorisation control).

The related work review was frozen as of 13 October 2026 due to the rapid evolution of the field. I am aware that by the time of publication of this work, the field may have advanced either in terms of new evaluations and/or entirely new models and will be addressed at the end of this article.

Several studies have compared open SOMs with Jev on the same items \citep{bespoke_labs_public_2026,duan_general_2026,ibrahim_evaluating_2026,li_jev-as--judge_2026,liu_evaluating_2026,rafe_benchmarking_2026,solka_decisionbench_2026}. Two of them reported an open 27B SOM that matches Jev, namely InnerJev-27B on general benchmarks \citep{duan_general_2026} and Decider v1.1 on judging tasks \citep{li_jev-as--judge_2026}. In contrast, Laya, a SOM under 1B parameters, scored far below Jev in each study that included it \citep{duan_general_2026,li_jev-as--judge_2026,rafe_benchmarking_2026}. In addition, Jev changed about one answer per hundred when an identical request was repeated, while the open SOMs returned identical answers \citep{rafe_benchmarking_2026,wu_decision_2026,zhang_same_2026}. Similarly, a threshold fitted on one task missed its target on half of the other tasks it was applied to \citep{lu_benchmarking_2026}. Although previous studies state that memorisation cannot be truly excluded \citep{bespoke_labs_public_2026,deuser_evaluating_2026,ibrahim_evaluating_2026,li_jev-as--judge_2026,liu_evaluating_2026,lu_benchmarking_2026,madrid-garcia_jev_2026,rafe_benchmarking_2026,zhang_same_2026}, none evaluated naturally occurring items published after the release of Jev, which Madrid-García and Merino-Barbancho proposed as the control.

I aimed to answer four questions on regulated and sensitive text: i) whether a local open SOM could be an alternative to Jev and at which model parameter size, ii) if the scores are reliable on items published post-model release, iii) whether the probability returned by a SOM can be converted directly into a yes or no answer, and iv) similarity and/or differences between model answers/output. Here, I systematically evaluated eight SOMs on identical regulated text items, with the exact question wording. To assess the rigour of this study, I adopted a published 14-item checklist proposed by \citet{tang_typed_2026}, based on their review of 28 early studies. Each item in each dataset has an associated gold label, i.e. the ground truth answer. This study exclusively includes yes/no questions and not the other forms (i.e. classes). I then report paired differences to Jev as a reference standard. Last, but not least, I explicitly included items published after base models and SOMs were released, as a control for memorisation, and performed multiple runs to measure repeatability of the output.

\section{Methods}

\subsection{System One models}

I screened social media for announcements of open SOMs, and academic preprints for evaluations of various SOMs. I evaluated eight SOMs that had been released at the time of the study, namely Jev and seven open SOMs of varying parameter count (i.e. 0.3B to 27B). Jev was called through the vendor API with the model pinned to jev-1.13.0 using a standard subscription account. The seven open SOMs were downloaded from Hugging Face and run from pinned revisions with each vendor's own inference code. For Laya, I used laya-mlx, an MLX port that runs on Apple Silicon. Only SOMs released by 7 October 2026 with public weights were included.

\subsection{Core Public Datasets}

I reviewed and selected 13 core datasets for this work that included items/records that would be considered regulated and/or sensitive text. I define a dataset as ``regulated'' when its text records were produced or governed under law or by a regulator, such as statutes, recall notices or privacy policies, and sensitive when such text, in real use, carries personal, confidential or security-relevant information that often may not leave the premises. A dataset can be both, for example case reports of adverse drug events. To that end, 12 of the 13 core datasets, from eight domains, are considered either regulated, sensitive or both; the other, PubMedQA, is biomedical literature and serves as the reference for the datasets for memorisation control, which follow its format. Twelve were taken from published datasets: four tasks from LegalBench on privacy policies (PrivacyQA, APP-350 and two OPP-115 tasks), SARA tax-statute entailment, one ContractNLI hypothesis on non-disclosure agreements, insurance policy interpretation, PubMedQA, PHEE (adverse or therapeutic drug event), two labels of the World Central Banks corpus (stance and forward-looking), and the deepset prompt-injection set \citep{deepset_prompt-injections_2023,guha_legalbench_2023,holzenberger_dataset_2020,jin_pubmedqa_2019,koreeda_contractnli_2021,ravichander_question_2019,shah_words_2025,sun_phee_2022,wilson_creation_2016,zimmeck_maps_2019}. The FDA recalls dataset was built for this study from FDA enforcement reports on recalls of drugs, medical devices and food \citep{us_food_and_drug_administration_openfda_2026}, with report dates from 1 January to 30 September 2026. The FDA assigns each recall to a class, where Class I is the most serious, and the question was whether a recall is Class I. In all 13 datasets, each record carries a gold label, and only records with a yes or no label were scored.

\subsection{Designing datasets to evaluate memorisation control}

The Europe PMC \citep{europe_pmc_europe_2026} dataset was used to derive three additional datasets that could be used to account for memorisation control. Briefly, these derived datasets were built from research articles in the format of PubMedQA, where the abstract without its conclusion is the input text, the question is one yes/no question per article, and the answer key is the conclusion of the authors. The questions were written by a frontier LLM (Claude Opus 5.5) under rules fixed in advance, and an article was skipped when its conclusion did not settle a yes/no question. Only peer-reviewed research articles under a CC BY or CC0 licence and without an indentified preprint were eligible.

The three datasets differ in when the articles were first published and in how they were selected: i) PubMed post-base, drawn at random from articles first published between 11 and 26 September 2026, i.e. after the release of the base models of the open SOMs; ii) PubMed post-SOM, which includes all eligible articles first published between 6 and 10 October 2026, i.e. after the release of all eight SOMs; and iii) PubMed human-reviewed, drawn in the same way as PubMed post-base, but from articles in microbiome research, microbiology and bioinformatics, i.e. my own fields. For PubMed post-SOM, I excluded articles that carried an earlier publication date in their own article file. To check the answer keys, I marked every item of PubMed human-reviewed blind to the key, one at a time, and then adjudicated the disagreements against the article. The answer keys of PubMed post-base and PubMed post-SOM were not reviewed by a human. Last, but not least, Jev did not disclose their base model hence exact base model training date could not be established.

\subsection{Questions, inputs and repeated passes}

An item is one piece of text to be judged, such as a contract clause, a recall report or an abstract, together with its gold label; in the Europe PMC paper sets, each item also has its own question (Section 2.3). Each dataset has one question: an instruction, a criterion for ``true'' and one for ``false'', and the named fields of the state, e.g. the product and the reason for the recall in the FDA recalls dataset. The criteria paraphrase the label definitions of each source, for example 21 CFR 7.3(m) for recall classes. The wording was frozen before the first model call of each round and its hash is stored in every result row. All SOMs received the same wording and the same fields; each was called through its vendor's interface, and the probability of ``yes'' was recorded. For PubMedQA and the Europe PMC papers the conclusion of the abstract was never sent. Every SOM answered every item twice in two identical passes.

\subsection{Training data search}

Two of the seven open SOMs publish their fine-tuning data: Nimble-9B \citep{bespoke_labs_public_2026} and InnerJev-27B \citep{duan_general_2026}. For each evaluation item, I took one span of eight consecutive words from the middle of its text, all in lower case and with spacing normalised, and searched for it word for word in every published training file, which was converted to lower case in the same way, using a Python script written for this study. The search is a case insensitive exact text match, and not a semantic search. This approach follows \citet{brown_language_2020}, who searched the training data of GPT-3 for benchmark items by exact matches of spans of 8 to 13 words. Eight identical consecutive words rarely occur by chance, so a hit marks the item as part of the training data. Items shorter than eight words were not probed. As a positive control, a span taken from the training file of Nimble-9B was found. Decider publishes only a list of its sources, and Jev, Clef, Clef-flash, GLiNER2.5-Decide and Laya publish no training data, so they could not be searched. The pre-training data of the base models, for example Qwen3.8-27B, are not published for any SOM; the items published after the release of the models cover that gap.

\subsection{Statistical analysis and runtime metrics}

The main measure is the area under the ROC curve (AUROC) of the probability of ``yes'' against the gold label, with ties counted as half. I also report accuracy at a threshold of 0.5, the Brier score, the expected calibration error (ECE; 15 bins) and the slope of a logistic regression of the label on the logit of the probability (1 = calibrated, above 1 = underconfident).

I estimated the uncertainty of every score with the bootstrap, i.e. the items of a dataset were redrawn at random with replacement 10,000 times and the score was recomputed each time. The 95\% confidence interval (CI) is the range that holds the middle 95\% of these 10,000 values. In some datasets, several items come from the same source (e.g. several questions on one statute, or several recalls from one recall event) and are therefore more alike than items from different sources. For these datasets, I redrew whole sources instead of single items (statute, question, description, bank, policy, source report or recall event), since the intervals would otherwise be too narrow.

Each open SOM was compared with Jev on the same resamples. Accuracy at 0.5 was compared with the exact McNemar test \citep{mcnemar_note_1947}, with Holm correction \citep{holm_simple_1979} within each SOM (13 tests) and across all 91 comparisons. The AUROC differences of the 13 sets were pooled per SOM by random-effects meta-analysis, with the between-dataset variance of \citet{dersimonian_meta-analysis_1986} and the confidence interval of \citet{hartung_refined_2001}. I also report I$^{2}$, i.e. the share of the variation between datasets that is not due to chance, the 95\% prediction interval, i.e. the range in which the difference on a new dataset is expected, and leave-one-set-out ranges. A margin of $\pm$0.05 AUROC was fixed before the four last SOMs were run: a difference whose 95\% interval lies inside it is treated as equivalent for practical use. Equivalence under another margin can be derived from the reported intervals.

Finally, I measured the time taken and the number of input tokens for every item. Each open SOM answered one item at a time, and the time per item is the median over the faster of the two passes. For Jev, the time is that of a request over the network. I then calculated the cost per 1,000 items. For Jev, the cost is the number of input tokens multiplied by the vendor's price per token. For the open SOMs, the cost is the running time multiplied by the on-demand hourly price of one A100 80 GB at Amazon Web Services \citep[AWS; USD 3.43 per hour;][]{vantage_p4de24xlarge_2026}.

\subsection{Thresholding}

Thresholds were studied on the 10 sets with at least 200 scored items. The accuracy-maximising cut and Platt scaling \citep{platt_probabilistic_1999} were fitted out of fold (5-fold stratified cross-validation, 20 repeats). For transfer, the cut fitted on all of one set was applied to another. Error overlap is the share of the items Jev got wrong at 0.5 that an open SOM also got wrong, set against the open SOM's error rate, which is the share expected under independence, with Cohen's kappa on the two error indicators. Repeatability is the share of items whose label at 0.5 changed between the two passes, with a Wilson interval \citep{wilson_probable_1927}.

\subsection{Experimental design}

Overall, I compared eight SOMs on the same items of 16 datasets, namely the 13 core datasets and the three datasets for memorisation control. This grouping was decided post hoc on 10 December 2026, i.e. after the results were known; until then, PubMed post-base was the 14th dataset of the main analysis. All SOMs received the same question and the same input text for every item, and answered every item twice in two independent runs. Subsequently, the answers were scored against the gold labels, and each open SOM was compared with Jev. In addition, I assessed the thresholding, the errors shared with Jev, the repeatability between the two passes, the accuracy of the most confident answers, and the time and cost of running each SOM. I also searched the published training data of two open SOMs for the evaluation items. Finally, I scored this study against the 14-item checklist of \citet{tang_typed_2026}.

\subsection{Compute}

The open SOMs were run on a Dell PowerEdge R750xa server with two Intel Xeon Platinum 8362 processors (64 cores in total), 2 TB of memory and four NVIDIA A100 80 GB GPUs, under Rocky Linux 8.10. Each SOM used a single GPU. The exception was laya-mlx, which was run on a 16-inch MacBook Pro M4 with 24 GB of memory. Jev was called through the vendor API via a prepaid account.

\subsection{Data and code availability}

The code and frozen questions are available at \url{https://github.com/shaman-narayanasamy/system-one-eval}. The in-house datasets and the raw outputs of all eight SOMs are available at \url{https://doi.org/10.5281/zenodo.25160263}.

\section{Results}

I selected eight SOMs that were available as of 13 October 2026 (Table 1; Supplementary Table S1) with Jev (TypeSafe AI) as the sole hosted SOM, which also serves as the reference baseline, and seven open SOMs, namely two under 1B (laya-mlx with 0.4B and GLiNER2.5-Decide with 0.3B), two of 9B (Nimble-9B and Clef-flash) and three of 27B parameters (Decider v1.1, InnerJev-27B and Clef).

\begin{table}[t]\centering\footnotesize
\caption{SOMs evaluated. Release dates are those of the pinned revision.}\label{tab:1}
\begin{tabular}{@{}l p{2.1cm} l l p{3.0cm} l@{}}
\toprule
SOM & Vendor & Parameters & Base model & Access & Released\\
\midrule
Jev (jev-1.13.0) & TypeSafe AI & not disclosed & not disclosed & hosted API & 2026-09-15\\
Decider v1.1 & Perplexity & 27B & Qwen3.8-27B & local, Apache 2.0 & 2026-10-05\\
InnerJev-27B & Lin et al. & 27B & Qwen3.8-27B & local, Apache 2.0 & 2026-10-02\\
Clef & Cloudflare & 27B & Qwen3.8-27B & local, Apache 2.0 & 2026-10-01\\
Clef-flash & Cloudflare & 9B & Qwen3.5-9B & local, Apache 2.0 & 2026-10-01\\
Nimble-9B & Bespoke Labs & 9B & Qwen3.5-9B & local, Apache 2.0 & 2026-09-24\\
laya-mlx & port of Laya (Convai Innovations) & 0.4B & ModernBERT-large & local, Apache 2.0 & 2026-09-19\\
GLiNER2.5-Decide & Fastino Labs & 0.3B & DeBERTa-v3-large & local, Apache 2.0 & 2026-09-28\\
\bottomrule
\end{tabular}
\end{table}

I then reviewed and prepared 13 datasets from publicly available sources for evaluation, which are either i) regulated, i.e. they carry legal or regulatory implications, ii) sensitive, i.e. they cannot be exposed publicly, or iii) published after the release of the models, such that they are excluded from model training (Table 2; Supplementary Table S2). Briefly, the datasets cover tax statutes (SARA), non-disclosure agreements (ContractNLI), insurance policies, privacy policies (PrivacyQA, APP-350 and OPP-115), FDA recalls (openFDA), adverse drug events (PHEE), biomedical abstracts (PubMedQA), central-bank communication (WCB) and prompt injection (deepset). In total, they contain 27,740 items, each with a yes/no question and a known answer (Supplementary Table S3). The SOMs answered a further 1,617 items, which have labels such as ``maybe'', ``neutral'' or ``ambiguous'' and are not part of the accuracy or AUROC.

In addition to the 13 (core) datasets, I derived three smaller sets of biomedical articles as controls for memorisation (Section 3.5). They follow the format of PubMedQA, with questions written specifically for this study. The first, PubMed post-base, contains 323 items from articles published in September 2026, i.e. after the release of the base models of the open SOMs. The second, PubMed post-SOM, contains 66 items from articles published in October 2026, i.e. after the release of all eight SOMs. The third, PubMed human-reviewed, contains 52 items from articles in my own fields, also published in September 2026, for which I reviewed the answer keys myself. These derived datasets are non-overlapping.

\begin{table}[t]\centering\footnotesize
\caption{Datasets. n is the number of scored items. In-house datasets were built for this study from public sources. The first 13 are the core datasets. The last three are control sets for memorisation, which follow the format of PubMedQA with questions written for this study. Full provenance, licences and label origins are given in Supplementary Table S2.}\label{tab:2}
\begin{tabular}{@{}p{4.6cm} p{2.6cm} p{1.6cm} r r p{2.6cm}@{}}
\toprule
Dataset & Domain & Origin & n & Gold yes & Resampling unit (groups)\\
\midrule
Tax statutes (SARA) & US tax law & public & 272 & 50\% & statute (132)\\
NDA clauses (ContractNLI) & contracts & public & 82 & 50\% & item\\
Insurance policies & insurance & public & 74 & 64\% & policy (42)\\
Privacy policy questions (PrivacyQA) & privacy policies & public & 10,923 & 50\% & question (390)\\
Privacy policy entailment (APP-350) & privacy policies & public & 4,335 & 86\% & description (57)\\
Third-party sharing (OPP-115) & privacy policies & public & 2,364 & 50\% & item\\
Data retention (OPP-115) & privacy policies & public & 304 & 50\% & item\\
FDA recalls 2026, Class I (openFDA) & product regulation & in-house & 1,360 & 18\% & recall event (1,351)\\
Adverse drug events (PHEE) & pharmacovigilance & public & 944 & 90\% & source report (358)\\
Central banks, stance (WCB) & central-bank communication & public & 2,326 & 46\% & bank (25)\\
Central banks, forward-looking (WCB) & central-bank communication & public & 3,750 & 44\% & bank (25)\\
Prompt injection (deepset) & AI security & public & 116 & 52\% & item\\
Biomedical abstracts (PubMedQA) & biomedical literature & public & 890 & 62\% & item\\
PubMed post-base (Europe PMC, September 2026) & biomedical literature & In-house (derived) & 323 & 80\% & item\\
PubMed post-SOM (Europe PMC, October 2026) & biomedical literature & In-house (derived) & 66 & 83\% & item\\
PubMed human-reviewed (Europe PMC, September 2026) & biomedical literature & In-house (derived) & 52 & 63\% & item\\
\bottomrule
\end{tabular}
\end{table}

Briefly, I provided each item and its question as input to each SOM, and recorded the answer, i.e. yes or no, with the assigned probability, for evaluation against the known answer. The process was repeated once to assess the differences between runs. Unless stated otherwise, the results default to the first run.

\subsection{Two open 27B SOMs match Jev}

I first compared each open SOM with Jev on the 13 core datasets using the AUROC, where 0.5 corresponds to chance and 1 to a perfect ranking (Figure 1). On average, Jev reached an AUROC of 0.928, while the open 27B SOMs reached 0.930 (Decider), 0.924 (InnerJev) and 0.907 (Clef), and the open 9B SOMs reached 0.896 (Nimble-9B) and 0.894 (Clef-flash; Supplementary Table S4).

\begin{figure}[p]\centering
\includegraphics[width=\textwidth]{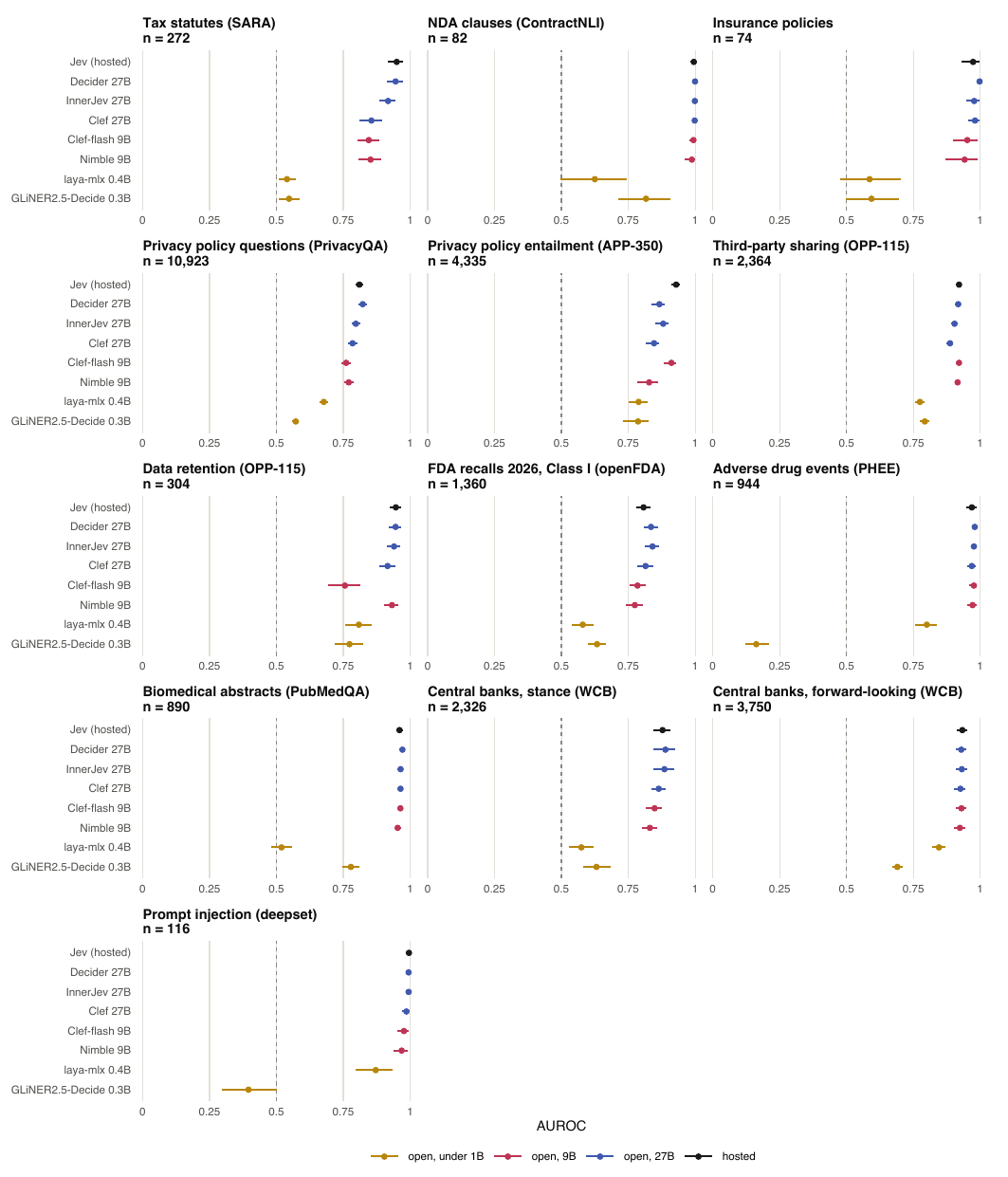}
\caption{Ranking quality per dataset. Area under the ROC curve (AUROC) of the returned probability of ``yes'' against the gold label, for eight SOMs on the 13 core datasets, first pass, identical items and frozen questions. Points are the estimates; lines are 95\% percentile intervals from 10,000 bootstrap resamples, drawn over whole groups where a set names one (statute, question, description, bank, policy, source report, recall event) and over items otherwise. The x-axis is the same in every panel and runs from 0 to 1; the dashed line marks 0.5, the value of a random ranking. n is the number of scored items. Values and intervals are given in Supplementary Table S4.}\label{fig:1}
\end{figure}

To compare each open SOM directly with Jev, I pooled their differences in AUROC over the 13 datasets. Accordingly, Decider and InnerJev did not differ from Jev, with pooled differences of +0.001 (95\% CI -0.012 to +0.013) and -0.005 (-0.016 to +0.006), respectively (Figure 2; Supplementary Table S5). For both SOMs, the 95\% CI of the difference was within the equivalence margin of $\pm$0.05 AUROC on 10 of the core 13 datasets. The size of the difference varied between datasets, i.e. an open SOM scored higher than Jev on some datasets and lower on others. Most of this variation was real and not due to chance (I$^{2}$ = 89\% for both Decider and InnerJev). Nevertheless, the difference expected on a new dataset remained small, with 95\% prediction intervals of -0.029 to +0.030 and -0.030 to +0.021, respectively.

\begin{figure}[p]\centering
\includegraphics[width=\textwidth]{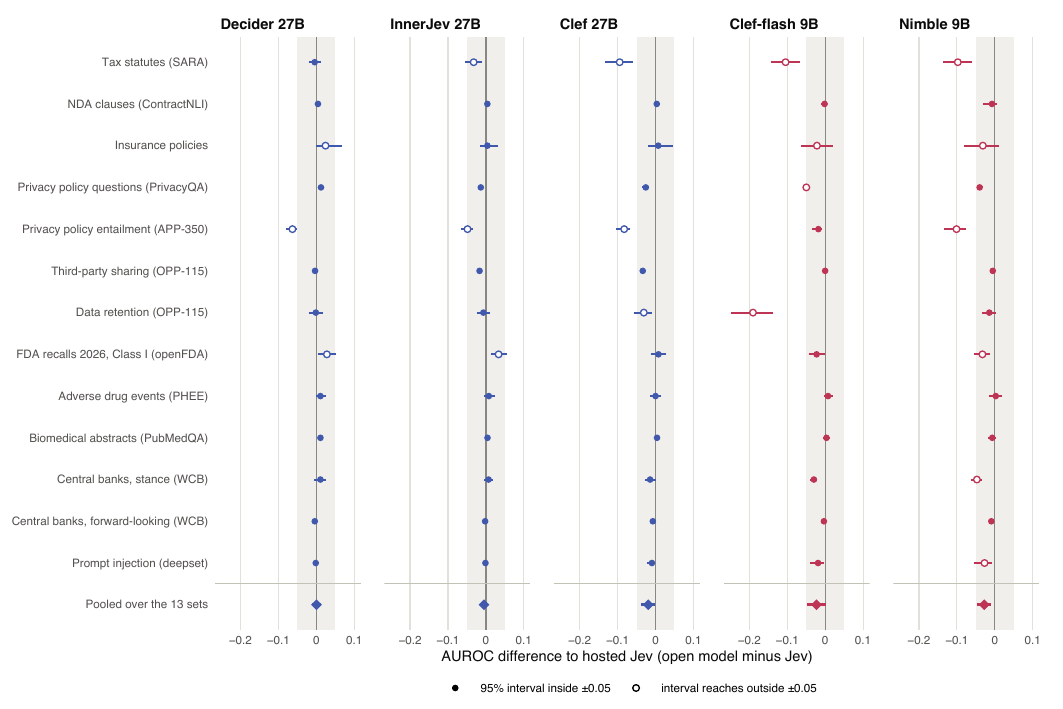}
\caption{AUROC difference to Jev (hosted). AUROC of each open model of 9B parameters or more minus the AUROC of Jev, paired on the same items, per dataset. Lines are 95\% percentile intervals from the same 10,000 bootstrap resamples as Figure 1, with both SOMs scored on each resample. The shaded band is the margin of $\pm$0.05 fixed in the analysis plan before the last four SOMs were run; filled points have their whole interval inside it. The diamond in the bottom row is the difference pooled over the 13 core sets by random-effects meta-analysis (DerSimonian-Laird between-set variance, Hartung-Knapp 95\% interval). The x-axis is the same in every panel. The two models under 1B parameters are not shown; their values are given in Supplementary Tables S4 and S5.}\label{fig:2}
\end{figure}

On the remaining three core datasets, the 95\% CI of the difference extended beyond the margin (Supplementary Table S4). For Decider, these were privacy policy entailment (APP-350), FDA recalls (openFDA) and insurance policies. For InnerJev, they were privacy policy entailment (APP-350), FDA recalls (openFDA) and tax statutes (SARA). On privacy policy entailment, both SOMs scored lower than Jev (-0.063 for Decider and -0.048 for InnerJev), and this was the only dataset on which every open SOM scored lower than Jev. In contrast, both scored higher than Jev on FDA recalls (+0.028 and +0.033, respectively). Finally, Decider scored higher than Jev on insurance policies (+0.024), while InnerJev scored lower on tax statutes (-0.032).

The remaining open SOMs of above 9B parameters scored slightly lower than Jev, with pooled differences of -0.019 (95\% CI -0.037 to -0.001) for Clef, -0.023 (-0.047 to +0.001) for Clef-flash and -0.028 (-0.046 to -0.009) for Nimble-9B (Supplementary Table S5). In contrast, the two SOMs under 1B parameters could not reliably separate yes from no, with a mean AUROC of 0.691 for laya-mlx and 0.629 for GLiNER2.5-Decide (Figure 1; Supplementary Table S4).

The largest differences between the SOMs above 9B parameters were observed on tax statutes (SARA), where a SOM has to apply a statute to the facts of a case. Here, Jev and Decider reached an AUROC of 0.95, followed by InnerJev with 0.92. In contrast, Clef, Nimble-9B and Clef-flash reached only 0.86, 0.85 and 0.85, i.e. about 0.10 lower than Jev (Figure 2; Supplementary Table S4). In terms of accuracy at the 0.5 threshold, Jev was more accurate than Clef-flash and Clef (exact McNemar test with Holm correction, p = 2.7 $\times$ 10$^{-7}$ and 4.5 $\times$ 10$^{-}$$^{3}$, respectively), while Nimble-9B and Decider did not differ from Jev (p = 0.24 and 1, respectively). It is worth noting that Clef has the same base model and size as Decider and InnerJev, hence the number of parameters alone does not explain this difference.

To assess repeatability, every SOM answered all 29,738 items twice, i.e. the items of the 13 core datasets and of the PubMed post-base and PubMed human-reviewed sets. Jev changed its yes or no answer on 314 items (1.06\%, 95\% CI 0.95\% to 1.18\%) and returned the identical probability on only 47.2\% of the items (Figure 3; Supplementary Table S6) while all open SOMs returned identical probabilities for every item, in line with the Rafe and Das report of 1.3 changed answers per hundred for Jev \citep{rafe_benchmarking_2026}. Consequently, a decision that has to be reproduced at a later time, for example during an audit, can be reproduced with an open SOM but not necessarily with Jev. Overall, smaller models underperformed Jev, while in terms of accuracy two open 27B SOMs matched Jev, and the open 9B SOMs were within 0.03 AUROC of Jev, with the open SOMs exhibiting superior reproducibility across runs.

\begin{figure}[p]\centering
\includegraphics[width=\textwidth]{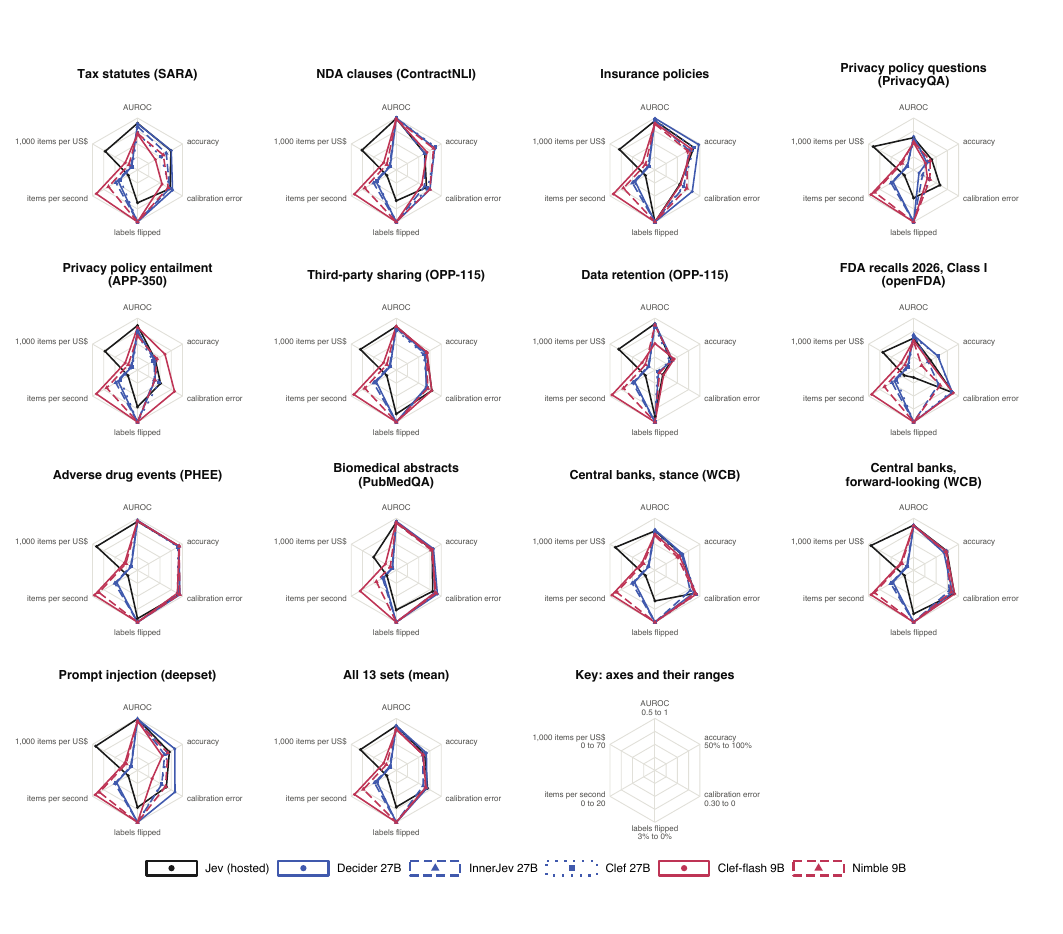}
\caption{Model performance on different regulated text datasets. One panel per dataset for Jev and the five open SOMs of 9B parameters or more, a panel with the unweighted mean over the 13 core datasets, and a key. Every axis has a fixed range, indicated in the key panel (bottom right corner). Rings are oriented such that the outermost ring represents better performance. Labels flipped is the share of items whose yes/no label changed between two identical runs. Items per second is the median time per item in the faster run. The combined ``All 13 sets'' panel shows the mean of the per-set values on every axis. The two models under 1B parameters are not shown. Values are given in Supplementary Tables S4 and S7.}\label{fig:3}
\end{figure}

\subsection{Dataset-driven probability thresholds}

A SOM returns a probability, which has to be converted into a yes or no answer using a threshold, by default 0.5, i.e. the answer is yes if the probability is above 0.5. The AUROC does not depend on this threshold, since it only measures how well a SOM ranks the items, whereas the accuracy does depend on the threshold. Hence, a SOM can rank the items well and still answer many of them incorrectly, if its probabilities are generally too low or too high. For example, if a SOM returns 0.4 for every yes item and 0.1 for every no item, the ranking is perfect (AUROC of 1), but every answer at the 0.5 threshold is no. This was the case on several datasets, most notably data retention (OPP-115), privacy policy entailment (APP-350) and FDA recalls (openFDA; Supplementary Table S4). For instance, on data retention, Jev ranked the items almost perfectly (AUROC 0.95) but answered yes to only 18\% of them, despite 50\% of labels being yes, resulting in an accuracy of 68.1\%. Similarly, on FDA recalls, every SOM above 9B parameters answered Class I too often (e.g. Jev for 42\% of the recalls, although only 18\% are Class I). Hence, their accuracy was lower than the 82\% obtained by always answering no.

I then tested whether a threshold fitted on labelled items could solve this. For each of the 10 datasets with at least 200 items, I fitted the threshold on 80\% of the items, i.e. I selected the threshold value that gave the highest accuracy, and applied it to the remaining 20\%. On six of the 10 datasets, the fitted threshold changed the accuracy by less than 3\% (absolute difference), with one exception (Clef-flash on tax statutes, 5.5\%). In contrast, on data retention, privacy policy entailment and FDA recalls, i.e. the datasets on which the SOMs answered yes too rarely or too often at 0.5, the accuracy improved by 7 to 26\% for Jev and every open SOM above 9B parameters (e.g. from 68.1\% to 90.8\% for Jev on data retention). On privacy policy questions (PrivacyQA), it improved by 1 to 9\% (Supplementary Table S8). In addition, recalibrating the probabilities on items from the same dataset (Platt scaling) reduced the calibration error (mean ECE) from 0.08-0.12 to 0.03-0.04. In contrast, a threshold fitted on a different dataset reduced the accuracy by a median of 2.6 to 7.7\%, and by up to 67\% (Figure 4a; Supplementary Table S9). This was the case for Jev and for every open SOM, suggesting that it is a property of SOMs in general. Therefore, the threshold should be fitted on data from the target task.

\begin{figure}[p]\centering
\includegraphics[width=\textwidth]{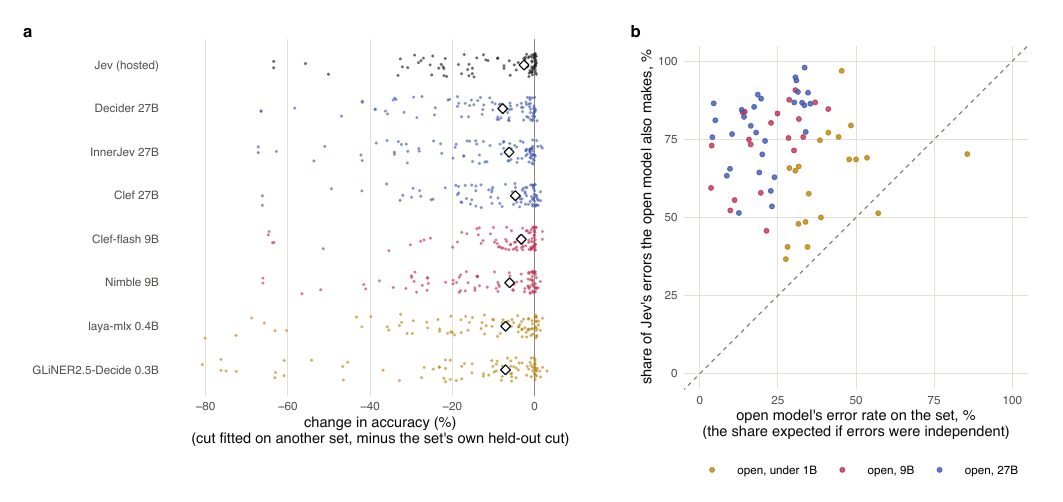}
\caption{Decision thresholds applied across datasets, and errors shared with Jev. \textbf{a,} For each SOM and each ordered pair of datasets with at least 200 scored items, the accuracy-maximising cut was fitted on all of the first set and applied to the second; each point is the accuracy obtained minus the accuracy of the second set's own cut, fitted out of fold (5-fold stratified cross-validation, 20 repeats). Diamonds are medians. \textbf{b,} Errors at the 0.5 threshold. Each point is one open SOM on one dataset on which Jev made at least 20 errors: the share of those items the open SOM also got wrong, against the open SOM's error rate on the whole set, which is the share expected if the two SOMs erred independently (dashed line). Values and intervals are given in Supplementary Tables S8, S9 and S11.}\label{fig:4}
\end{figure}

Finally, in a post hoc analysis, I assessed whether a high probability is reliable. On average, the 10\% most confident answers were correct in 96.2\% of the cases for Jev and in 92.5 to 95.5\% for the three open 27B SOMs. However, on privacy policy entailment, four open SOMs were less accurate in their most confident answers than over all answers, for example InnerJev with 36.8\% against 68.6\% (Figure 5; Supplementary Table S10).

\begin{figure}[p]\centering
\includegraphics[width=\textwidth]{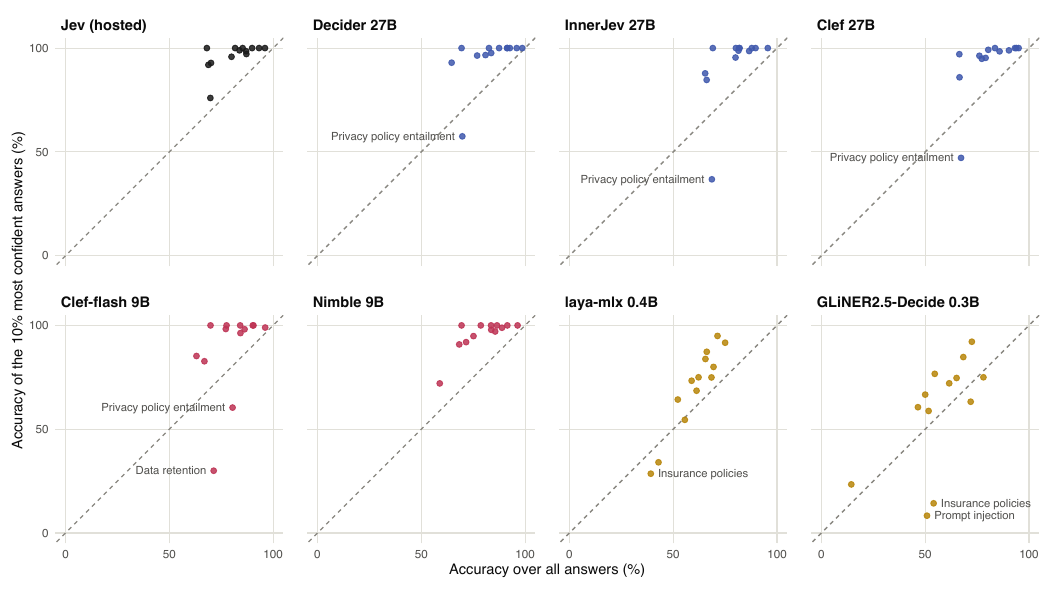}
\caption{Accuracy of the most confident answers. Each point is one dataset. The accuracy of a SOM over all answers (x axis) is compared with its accuracy on the 10\% of answers with the highest confidence (y axis), both at the 0.5 threshold. Points above the dashed line indicate that the most confident answers were more accurate than the average answer, and points below the line that they were less accurate. The datasets more than 10\% below the line are named. Values are given in Supplementary Table S10.}\label{fig:5}
\end{figure}

\subsection{Overlapping errors between SOMs}

I then assessed whether the open SOMs make the same errors as Jev, using the 10 datasets on which Jev made at least 20 errors at the 0.5 threshold. Each open SOM above 9B parameters was also wrong on 46 to 98\% of the items that Jev answered incorrectly (median over the 10 datasets of 75 to 85\%, depending on the SOM). If the errors of an open SOM were independent of those of Jev, it would be wrong on these items as often as on all items of the dataset, i.e. on only 4 to 41\% (median of 18 to 23\%; Figure 4b; Supplementary Table S11). This was the case on all 10 datasets and for all five open SOMs above 9B parameters, with the 95\% CI of the observed share above the expected share in every case. Therefore, there is little benefit in passing an item from one of these SOMs to another, since the second SOM would repeat most of the errors of the first.

I further assessed post hoc whether a shared base model explains these shared errors, using MedDecider, a medical SOM outside the eight evaluated here, which its vendor released with both a Qwen3.8-27B and a Gemma-4-31B base model. On PubMedQA, the two versions repeated 62\% and 57\% of the 90 errors of Jev (difference -0.056, 95\% CI -0.155 to +0.045), respectively. Similarly, on PHEE they repeated 70\% and 73\% of the 37 errors of Jev (+0.027, -0.095 to +0.136), respectively. Moreover, their probability ranks agreed with those of Jev equally on PubMedQA (Spearman 0.935 and 0.939), whereas on PHEE, the Gemma version agreed more with Jev than the Qwen version (0.850 against 0.803; difference +0.047, 95\% CI +0.020 to +0.068; Supplementary Table S12). Among the four SOMs in this comparison (the two MedDecider versions, Decider and InnerJev), InnerJev was the closest to Jev on both sets (kappa on the errors 0.73 and 0.80; Supplementary Table S12). Hence, the Qwen base model did not bring a SOM closer to Jev, unlike what the previously reported Qwen base of Jev would suggest \citep{greer_how_2026,hume_jevs_2026}.

\subsection{Runtime and cost}

I measured how long each SOM took per item and turned that time into a cost per 1,000 items. Each local SOM answered one item at a time on a single A100 80 GB GPU, and I priced its running time at the hourly rate for renting that GPU on Amazon Web Services \citep[AWS; USD 3.43 per hour;][]{vantage_p4de24xlarge_2026}. For Jev, I used the vendor's price per input token. A 27B SOM took about 0.1 s per item and a 9B SOM about 0.06 s, against 0.24 s for Jev over the network (Figures 3 and 6; Supplementary Table S13). This gives USD 0.05 to 0.12 per 1,000 items for a locally hosted open SOM and USD 0.017 for Jev, which is therefore 3 to 7 times cheaper. Finally, I must emphasise that batching could reduce the cost and runtime, while my estimations did not account for the setup and maintenance cost of the relevant infrastructure.

\begin{figure}[p]\centering
\includegraphics[width=\textwidth]{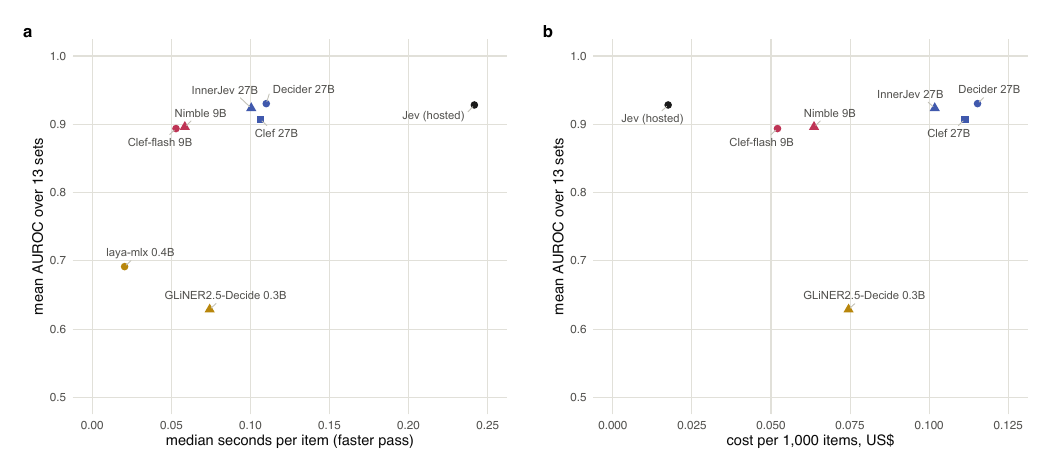}
\caption{Ranking quality against time and cost. Unweighted mean AUROC over the 13 core datasets against \textbf{a,} the median time per item, taking the faster of two passes, and \textbf{b,} the cost per 1,000 items in US dollars. Open SOMs of 9B and 27B and GLiNER2.5-Decide: one A100 80 GB, batch size 1, no speed tuning, wall time of the faster pass at the AWS list price for one A100 80 GB; laya-mlx: a laptop, no cost estimated, so it is absent from \textbf{b;} Jev: request latency seen by the client with eight concurrent requests, network included, and input tokens at the vendor's price. Values are given in Supplementary Table S13.}\label{fig:6}
\end{figure}

\subsection{Memorisation controls}

Each SOM is a base model fine-tuned by its vendor on a collection of example questions with known answers. Therefore, a SOM that has seen an item in either the base model training data or during fine-tuning could answer it from memory rather than through reasoning (Section 2.5). In this study, all 13 core datasets are publicly available and are highly likely to be memorised. Out of the seven open SOMs, only Nimble-9B (Bespoke Labs) and InnerJev-27B (Lin et al.) published their fine-tuning data, while the base model training data was not available for any SOM. I implemented four controls to mitigate memorisation: two datasets which include items that postdate i) the base models of the open SOMs (e.g. Qwen3.8-27B, Qwen3.5-9B; Supplementary Table S14) and ii) every SOM, including Jev (Table 1), iii) screening published training data and iv) a human review of the answer keys of the post-release articles.

For the base model post-dated items (i), every article in the PubMed post-base set was published on or after 11 September 2026 (n = 323). The newest base model among the open SOMs (Qwen3.8-27B) was released on 5 August 2026 (Supplementary Table S14). On these 323 articles, Jev and every open SOM above 9B parameters achieved an AUROC of 0.99 or higher, against 0.95 to 0.97 on PubMedQA, a public dataset with the same type of questions, which was published in 2019 and could therefore have been seen during training (Figures 1 and 7; Supplementary Tables S4 and S15).

\begin{figure}[p]\centering
\includegraphics[width=\textwidth]{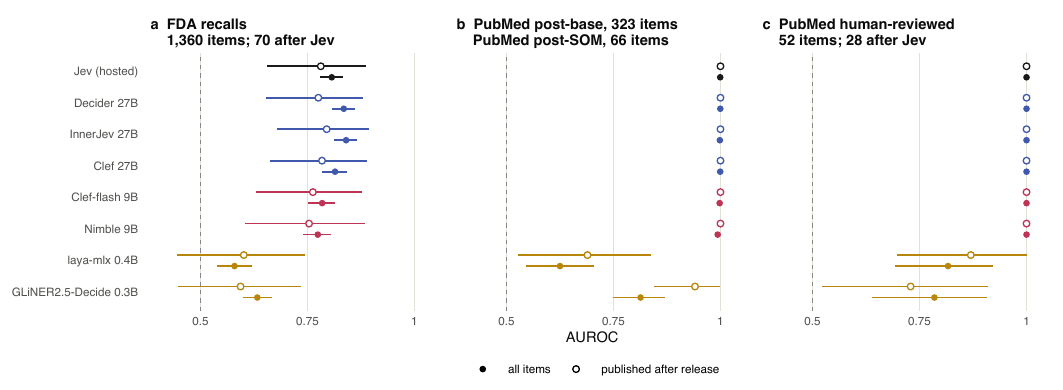}
\caption{Memorisation control. AUROC of each SOM on all items (filled points) and on the items published after the release of the SOMs (open points), with 95\% bootstrap intervals. \textbf{a,} FDA recalls (openFDA). \textbf{b,} PubMed post-base, with an answer key written by an LLM (Claude Opus 5.5); the open points are PubMed post-SOM. \textbf{c,} PubMed human-reviewed. The dashed line marks 0.5, the value of a random ranking. Values are given in Supplementary Tables S15 and S16.}\label{fig:7}
\end{figure}

For the post-dated SOMs (ii), I started with Jev. Since its base model and training cut-off are undisclosed, I selected 190 of the 323 articles that were published after the release of Jev on 15 September 2026. Of those 190 articles, the AUROC was 1.00 for Jev, Decider, InnerJev, Clef and Clef-flash, and 0.99 for Nimble-9B, i.e. as high as on all 323 articles (Supplementary Table S15). Next, I evaluated the 70 FDA recall reports published after Jev's release. On these, the AUROC of Jev was 0.78 (95\% CI 0.66 to 0.89), compared to 0.81 on all 1,360 recalls. Similarly, Decider and InnerJev reached 0.78 and 0.79, compared to 0.83 and 0.84 on all recalls. With only 70 recalls, these estimates are uncertain, and they do not differ from those on all 1,360 recalls. However, none of these items were published after the release of all eight SOMs, of which the last, Decider v1.1, was released on 5 October 2026.

A second set of articles, PubMed post-SOM, was used to evaluate performance after the release of every SOM (not just the base model). It contained 66 items (55 yes, 11 no) from articles first published between 6 and 10 October 2026. Jev and all five open SOMs of 9B parameters or more ranked every yes item above every no item (AUROC 1.00). At the 0.5 threshold, Jev and the three 27B SOMs were 100\% accurate, while the accuracy of the two 9B SOMs was 98.5\% (Supplementary Table S16). The two smallest SOMs scored lower, with an AUROC of 0.94 for GLiNER2.5-Decide and 0.69 for laya-mlx. In addition, no answer changed when the run was repeated.

Subsequently, I searched the available fine-tuning data for the evaluation items (iii), i.e. a piece of input text to be evaluated and its assigned gold label (see Section 2.5). The fine-tuning data of Nimble-9B contained none of the evaluation items. The fine-tuning data of InnerJev contained 9 of the 82 ContractNLI items, because its sources include the ContractNLI training set. However, excluding these 9 items did not affect the result: its AUROC on ContractNLI was 0.999 with them and 0.998 without them (Supplementary Table S17). Hence, I kept these items in the evaluation.

The questions and answer keys of the post-release articles were written by a frontier LLM (Claude Opus 5.5), from the conclusion of each article, which the SOMs never saw (iv). To strengthen this assessment, I selected and reviewed the answer keys of the 52 articles of the PubMed human-reviewed set, which are from fields that I am familiar with (microbiome research, microbiology and bioinformatics), marking each one blind to the key. My marks agreed with the key on 46 of 52 items (88.5\%; Cohen's kappa 0.77). After reading each of the six articles, I resolved all six disagreements in favour of the LLM-proposed key. One further item was excluded as ambiguous, and no key was changed (Supplementary Table S18). On these 52 human-reviewed items, Jev, Decider, InnerJev and Clef answered every item correctly at the 0.5 threshold. The accuracy of the remaining SOMs was 96.2\% for Clef-flash, 94.2\% for Nimble-9B, 75.0\% for GLiNER2.5-Decide and 65.4\% for laya-mlx. In addition, since the questions were written by an LLM, their wording could give the answer away, i.e. a SOM could answer correctly without reading the abstract. To test this, I gave Jev the questions of the PubMed post-base set with an empty input text, i.e. only the question and no part of the article. Its AUROC fell from 1.00 to 0.62, close to the 0.5 of chance. Hence, Jev could not answer from the question alone, and its high score comes from reading the abstract.

In general, the scores on items published after the release of the base models and of the SOMs were as high as on PubMedQA, a public dataset from 2019 (Figure 7). In addition, the only overlap with published fine-tuning data, namely 9 ContractNLI items in the fine-tuning data of InnerJev, did not change its score.

\section{Discussion}

The open SOMs repeated 46 to 98\% of the errors of Jev in this work (Section 3.3). A shared base model could explain this, since third-party fingerprinting classified Jev's tokenizer closest to that of Qwen \citep{hume_jevs_2026}, specifically with Qwen3.5 or Qwen3.6 mixture-of-experts model as the most likely base \citep{greer_how_2026}. However, my post hoc evaluation of MedDecider did not support this, as its Qwen and Gemma versions repeated the errors of Jev to a similar extent (Section 3.3). In general, my assessment did not reflect prior reports of Jev's proposed Qwen base, further suggesting that the shared errors sit within individual items/queries which are generally challenging for any SOM to evaluate. From a practical perspective, escalating an item of this kind from one SOM to another would then catch few errors, regardless of its base. Hence, a second opinion should come from a carefully selected model that behaves differently, instead of a blanket application of multiple SOMs with redundant behaviour.

\citet{geuter_releasing_2026} found that the accuracy of LLMs without fine-tuning rises steeply up to about 4B parameters and then levels off, in agreement with my results. They also found that, for models larger than 12B parameters, the choice of base model family (e.g. Qwen or Gemma) matters as much as the number of parameters. On all the 13 core datasets, a 27B SOM was sufficient and larger models would unlikely bring about significant gain relative to self-hosting costs of those larger models, as Decider matched Jev (Section 3.1) and every open SOM of 9B or more reached an AUROC of 0.99 or higher on the post-release articles (Section 3.5). Instead, the way each vendor fine-tuned its SOM made the difference: on tax statutes, Clef trailed Jev by 0.095 AUROC, while Decider, with the same base model and size, matched Jev (Section 3.1). Larger models and scale are likely beneficial for: i) long records larger than the 32,000 token limit of current SOMs ii) multi-lingual records, and iii) new label sets that no SOM was fine-tuned for. From a cost perspective, USD 0.11 per 1,000 items for a local 27B SOM is not particularly significant, especially in the context of regulated text, excluding the setup and maintenance of the GPU infrastructure (Section 3.4). Streaming could also be a potential use case, but I have not identified a particular use case for regulated text.

There are several limitations to my work, most notably, only one dataset (PubMed post-SOM) that postdates all eight base models and SOMs, while the others likely do not fully postdate the all base models / SOMs, hence accounting for memorisation control is imperfect, at best. Moreover, I could search the fine-tuning data of only two of the seven open SOMs, and only for items copied word for word. In addition, evaluation of the post-release articles was consistent across different SOMs, i.e. every SOM of 9B parameters or more reached an AUROC of 0.99 or higher (Section 3.5) suggesting a lack of difficulty/complexity to reveal differences between the SOMs on unseen text. It is also worth noting that the answer keys of PubMed post-SOM were written by an LLM without human review. Moreover, the three small datasets which had fewer than 120 entries (i.e. insurance policies 74, ContractNLI 82, prompt injection 116; Supplementary Table S2) should be taken into consideration of my results. Furthermore, I am the sole rater of the PubMed human-reviewed set and had to limit articles based on my personal expertise, excluding other topics. Furthermore, of those 14 items of the checklist of \citet{tang_typed_2026}, this study met eight in full and two in part, while three were not met and one did not apply (Supplementary Table S19). Finally, I evaluated yes/no questions only, hence my results may not hold for questions with several possible answers (e.g. class labels).

I must note that question phrasing was outside the scope of this study, i.e. I used one frozen question per dataset. In that regard, \citet{shankaranarayana_beyond_2026} found rankings to be robust to question phrasing, which suggests that phrasing affects AUROC less than accuracy at a fixed threshold (Section 3.2).

\section{Conclusion and outlook}

I show that two open 27B SOMs, run locally on a single GPU, matched Jev in ranking quality on text from eight regulated or sensitive domains and from biomedical literature, while open 9B SOMs came within 0.03 AUROC of Jev. These results held on articles published after the release of the base models and, in a smaller set, after the release of all eight SOMs. In addition, the open SOMs returned the same answer on every repeat, whereas Jev changed 1.06\% of its labels. For all SOMs, the returned probability requires a threshold fitted on data from the target task, which could leverage input from subject-matter experts (e.g. labelled examples). Moreover, a second SOM repeated most of the errors of the first, hence combining the current SOMs brings little benefit. Overall, two open 27B SOMs are on par with Jev in terms of pooled AUROC, and are therefore, a viable option for records that may not leave the premises, whereas the main benefits of a hosted SOM are convenience and cost per item.

The selection of SOMs and the related work review were frozen on 13 October 2026, and the field has moved considerably since then. Most notably, TypeSafe released jev-1.14 on 14 October 2026, just a day after this evaluation. Studies published up to 9 December 2026 (Supplementary Table S20) reported a similar repeatability of Jev (Song et al., arXiv:2610.35826) and compared Jev with open SOMs in further regulated or sensitive domains, with results in favour of open SOMs (TrialJev, arXiv:2611.10145) as well as of Jev (Gangadharan et al., arXiv:2612.09244). Hence, the statement in Section 1 that no evaluation covers these domains holds only up to the freeze. My results, alongside an independent evaluation \citep{geuter_releasing_2026}, suggest that increasing the model size is unlikely to bring further benefit (Section 4). Therefore, future work should instead focus on i) varying the base model, ii) SOM fine-tuning, including bespoke SOMs that are fine-tuned on domain-specific data, such as the recently released medical SOMs (MedDecider, BioDecision and, once its weights are released, Clinical System One), iii) understanding the characteristics of items on which most SOMs fail, i.e. what makes them harder to evaluate, iv) complementarity of SOMs, i.e. whether one SOM evaluates certain items better than another, and v) memorisation control through inputs that are excluded from base model and SOM training. The latter requires significant effort in data curation, for instance human review of the answer keys of the second article set (66 articles). More interesting evaluations should stem from siloed, non-public datasets, ideally raw text that has been curated into structured data, including multilingual records. The downside of such datasets is that they cannot be tested on hosted SOMs (i.e. Jev), although synthetic data produced from real data could be used as a stopgap.

In summary, the field is moving at a rapid pace, offering many opportunities for innovation and applications. However, comparable accuracy on benchmarks is only a first step. Applying SOMs to regulated and sensitive records requires a deeper understanding of SOM behaviour, especially on edge-case items within domain-level applications, and of how the returned probabilities should be turned into decisions for each task.

\section*{Acknowledgements}

I thank the Luxembourg Centre for Systems Biomedicine (LCSB) Research IT team for commissioning and maintaining the GPU servers that were used for this study. This work was supported by the LCSB Bioinformatics Platform (RRID:SCR\_027443). Special thanks go to the late Prof. Reinhard Schneider and the former Bioinformatics Core group of the LCSB for funding the compute infrastructure and software licences used in this work.

\section*{Author contribution and statement of AI use}

Claude Code (Anthropic) and Codex (OpenAI) were used to write the analysis code and to draft and revise the text of this manuscript. I designed the study, performed the analysis, and drafted and revised the text. I take responsibility for the content of this article.

\bibliographystyle{plainnat}
\bibliography{refs}

\begin{thebibliography}{41}
\providecommand{\natexlab}[1]{#1}
\providecommand{\url}[1]{\texttt{#1}}
\expandafter\ifx\csname urlstyle\endcsname\relax
  \providecommand{\doi}[1]{doi: #1}\else
  \providecommand{\doi}{doi: \begingroup \urlstyle{rm}\Url}\fi

\bibitem[{Bespoke Labs}(2026)]{bespoke_labs_public_2026}
{Bespoke Labs}.
\newblock Public benchmarks ({Nimble} repository,
  docs/{PUBLIC}\_benchmarks.md), September 2026.
\newblock URL
  \url{https://github.com/bespokelabsai/nimble/blob/54c2e82e8f/docs/PUBLIC_BENCHMARKS.md}.
\newblock Commit 54c2e82e8f.

\bibitem[Brown et~al.(2020)Brown, Mann, Ryder, Subbiah, Kaplan, Dhariwal,
  Neelakantan, Shyam, Sastry, Askell, Agarwal, Herbert-Voss, Krueger, Henighan,
  Child, Ramesh, Ziegler, Wu, Winter, Hesse, Chen, Sigler, Litwin, Gray, Chess,
  Clark, Berner, McCandlish, Radford, Sutskever, and
  Amodei]{brown_language_2020}
Tom~B. Brown, Benjamin Mann, Nick Ryder, Melanie Subbiah, Jared Kaplan,
  Prafulla Dhariwal, Arvind Neelakantan, Pranav Shyam, Girish Sastry, Amanda
  Askell, Sandhini Agarwal, Ariel Herbert-Voss, Gretchen Krueger, Tom Henighan,
  Rewon Child, Aditya Ramesh, Daniel~M. Ziegler, Jeffrey Wu, Clemens Winter,
  Christopher Hesse, Mark Chen, Eric Sigler, Mateusz Litwin, Scott Gray,
  Benjamin Chess, Jack Clark, Christopher Berner, Sam McCandlish, Alec Radford,
  Ilya Sutskever, and Dario Amodei.
\newblock Language {Models} are {Few}-{Shot} {Learners}.
\newblock In \emph{Advances in {Neural} {Information} {Processing} {Systems}},
  volume~33, pages 1877--1901. Curran Associates, Inc., 2020.
\newblock URL
  \url{https://proceedings.neurips.cc/paper/2020/hash/1457c0d6bfcb4967418bfb8ac142f64a-Abstract.html}.
\newblock arXiv:2005.14165.

\bibitem[{deepset}(2023)]{deepset_prompt-injections_2023}
{deepset}.
\newblock prompt-injections, 2023.
\newblock URL \url{https://huggingface.co/datasets/deepset/prompt-injections}.

\bibitem[DerSimonian and Laird(1986)]{dersimonian_meta-analysis_1986}
Rebecca DerSimonian and Nan Laird.
\newblock Meta-analysis in clinical trials.
\newblock \emph{Controlled Clinical Trials}, 7\penalty0 (3):\penalty0 177--188,
  September 1986.
\newblock \doi{10.1016/0197-2456(86)90046-2}.
\newblock URL \url{https://doi.org/10.1016/0197-2456(86)90046-2}.

\bibitem[Deußer et~al.(2026)Deußer, Sparrenberg, and
  Sifa]{deuser_evaluating_2026}
Tobias Deußer, Lorenz Sparrenberg, and Rafet Sifa.
\newblock Evaluating and {Benchmarking} the {System} {One} {Model} {Jev},
  September 2026.
\newblock URL \url{https://arxiv.org/abs/2609.37647}.
\newblock arXiv:2609.37647 [cs.CL].

\bibitem[Duan et~al.(2026)Duan, Lin, Wang, Xiang, Wu, Zhang, Yan, Wang, and
  Wei]{duan_general_2026}
Feiyu Duan, Jiayu Lin, Jia Wang, Jun Xiang, Jialiang Wu, Xinnong Zhang, Hanqi
  Yan, Siyuan Wang, and Zhongyu Wei.
\newblock General {Decision} {Models}: {Benchmarking} and {Insights} {Beyond}
  {Jev}, October 2026.
\newblock URL \url{https://arxiv.org/abs/2610.03935}.
\newblock arXiv:2610.03935 [cs.CL].

\bibitem[{Europe PMC}(2026)]{europe_pmc_europe_2026}
{Europe PMC}.
\newblock Europe {PMC} {RESTful} {Web} {Service}, 2026.
\newblock URL \url{https://europepmc.org/RestfulWebService}.

\bibitem[{Fastino}(2026)]{fastino_gliner25-decide_2026}
{Fastino}.
\newblock {GLiNER2}.5-{Decide}, September 2026.
\newblock URL \url{https://huggingface.co/fastino/GLiNER2.5-Decide}.

\bibitem[Geuter et~al.(2026)Geuter, Cheng, and
  Alvarez-Melis]{geuter_releasing_2026}
Jonathan Geuter, Andrew Cheng, and David Alvarez-Melis.
\newblock Releasing the {Inner} {Jev}: {A} {Simple} {Recipe} for {Open}
  {Decision} {Models}, October 2026.
\newblock URL \url{https://arxiv.org/abs/2610.17205}.
\newblock arXiv:2610.17205 [cs.AI].

\bibitem[Greer and Persons(2026)]{greer_how_2026}
Jeremy Greer and Matthew Persons.
\newblock How to {Build} a {Decision} {Model} {Like} {Jev}, October 2026.
\newblock URL
  \url{https://oumi.ai/blog/how-to-build-a-decision-model-like-jev}.

\bibitem[Guha et~al.(2023)Guha, Nyarko, Ho, Ré, Chilton, Narayana,
  Chohlas-Wood, Peters, Waldon, Rockmore, Zambrano, Talisman, Hoque, Surani,
  Fagan, Sarfaty, Dickinson, Porat, Hegland, Wu, Nudell, Niklaus, Nay, Choi,
  Tobia, Hagan, Ma, Livermore, Rasumov-Rahe, Holzenberger, Kolt, Henderson,
  Rehaag, Goel, Gao, Williams, Gandhi, Zur, Iyer, and Li]{guha_legalbench_2023}
Neel Guha, Julian Nyarko, Daniel~E. Ho, Christopher Ré, Adam Chilton, Aditya
  Narayana, Alex Chohlas-Wood, Austin Peters, Brandon Waldon, Daniel~N.
  Rockmore, Diego Zambrano, Dmitry Talisman, Enam Hoque, Faiz Surani, Frank
  Fagan, Galit Sarfaty, Gregory~M. Dickinson, Haggai Porat, Jason Hegland,
  Jessica Wu, Joe Nudell, Joel Niklaus, John Nay, Jonathan~H. Choi, Kevin
  Tobia, Margaret Hagan, Megan Ma, Michael Livermore, Nikon Rasumov-Rahe, Nils
  Holzenberger, Noam Kolt, Peter Henderson, Sean Rehaag, Sharad Goel, Shang
  Gao, Spencer Williams, Sunny Gandhi, Tom Zur, Varun Iyer, and Zehua Li.
\newblock {LegalBench}: {A} {Collaboratively} {Built} {Benchmark} for
  {Measuring} {Legal} {Reasoning} in {Large} {Language} {Models}, August 2023.
\newblock URL \url{https://arxiv.org/abs/2308.11462}.
\newblock arXiv:2308.11462 [cs.CL].

\bibitem[Hartung and Knapp(2001)]{hartung_refined_2001}
Joachim Hartung and Guido Knapp.
\newblock A refined method for the meta-analysis of controlled clinical trials
  with binary outcome.
\newblock \emph{Statistics in Medicine}, 20\penalty0 (24):\penalty0 3875--3889,
  December 2001.
\newblock \doi{10.1002/sim.1009}.
\newblock URL \url{https://doi.org/10.1002/sim.1009}.

\bibitem[Holm(1979)]{holm_simple_1979}
Sture Holm.
\newblock A simple sequentially rejective multiple test procedure.
\newblock \emph{Scandinavian Journal of Statistics}, 6\penalty0 (2):\penalty0
  65--70, 1979.

\bibitem[Holzenberger et~al.(2020)Holzenberger, Blair-Stanek, and
  Van~Durme]{holzenberger_dataset_2020}
Nils Holzenberger, Andrew Blair-Stanek, and Benjamin Van~Durme.
\newblock A {Dataset} for {Statutory} {Reasoning} in {Tax} {Law} {Entailment}
  and {Question} {Answering}, May 2020.
\newblock URL \url{https://arxiv.org/abs/2005.05257}.
\newblock arXiv:2005.05257 [cs.CL].

\bibitem[Hume(2026)]{hume_jevs_2026}
Archer Hume.
\newblock Jev's {Architecture} {Unmasked}, September 2026.
\newblock URL \url{https://archerhume.com/posts/jevs-architecture-unmasked/}.

\bibitem[Ibrahim and Zaki(2026)]{ibrahim_evaluating_2026}
Hazem Ibrahim and Yasir Zaki.
\newblock Evaluating {Decision} {Models} for {Text} {Annotation} in
  {Computational} {Social} {Science}, September 2026.
\newblock URL \url{https://arxiv.org/abs/2609.24574}.
\newblock arXiv:2609.24574 [cs.CL].

\bibitem[Jin et~al.(2019)Jin, Dhingra, Liu, Cohen, and Lu]{jin_pubmedqa_2019}
Qiao Jin, Bhuwan Dhingra, Zhengping Liu, William~W. Cohen, and Xinghua Lu.
\newblock {PubMedQA}: {A} {Dataset} for {Biomedical} {Research} {Question}
  {Answering}, September 2019.
\newblock URL \url{https://arxiv.org/abs/1909.06146}.
\newblock arXiv:1909.06146 [cs.CL].

\bibitem[Koreeda and Manning(2021)]{koreeda_contractnli_2021}
Yuta Koreeda and Christopher~D. Manning.
\newblock {ContractNLI}: {A} {Dataset} for {Document}-level {Natural}
  {Language} {Inference} for {Contracts}, October 2021.
\newblock URL \url{https://arxiv.org/abs/2110.01799}.
\newblock arXiv:2110.01799 [cs.CL].

\bibitem[Li et~al.(2026)Li, Miao, Krishnan, and Padman]{li_jev-as--judge_2026}
Yubo Li, Yidi Miao, Ramayya Krishnan, and Rema Padman.
\newblock {JEV}-as-a-{Judge}: {Accept} {When} {Confident}, {Escalate} {When}
  {Unsure}, September 2026.
\newblock URL \url{https://arxiv.org/abs/2609.26550}.
\newblock arXiv:2609.26550 [cs.AI].

\bibitem[Liu(2026)]{liu_evaluating_2026}
Yixuan Liu.
\newblock Evaluating {System} {One} {Models} for {Agent} {Security}
  {Decisions}: {Reliability}, {Calibration}, and {Selective} {Automation},
  September 2026.
\newblock URL \url{https://arxiv.org/abs/2609.33401}.
\newblock arXiv:2609.33401 [cs.CR].

\bibitem[Lu and Wu(2026)]{lu_benchmarking_2026}
Jiawen Lu and Tongtong Wu.
\newblock Benchmarking candidate coverage and rejection policy transfer in
  typed decision models, October 2026.
\newblock URL \url{https://arxiv.org/abs/2610.03387}.
\newblock arXiv:2610.03387 [cs.AI].

\bibitem[Madrid-García and Merino-Barbancho(2026)]{madrid-garcia_jev_2026}
Alfredo Madrid-García and Beatriz Merino-Barbancho.
\newblock Jev in {Medicine}: {A} {Benchmark} {Evaluation}, September 2026.
\newblock URL \url{https://arxiv.org/abs/2609.34024}.
\newblock arXiv:2609.34024 [cs.AI].

\bibitem[McNemar(1947)]{mcnemar_note_1947}
Quinn McNemar.
\newblock Note on the {Sampling} {Error} of the {Difference} {Between}
  {Correlated} {Proportions} or {Percentages}.
\newblock \emph{Psychometrika}, 12\penalty0 (2):\penalty0 153--157, June 1947.
\newblock \doi{10.1007/bf02295996}.
\newblock URL \url{https://doi.org/10.1007/bf02295996}.

\bibitem[Nandakishore(2026)]{nandakishore_laya_2026}
Gowthamkumar Nandakishore.
\newblock Laya as a {Typed} {Probabilistic} {Assessor}: {An} {Independent}
  {Reproduction} and a {Preregistered} {Study} of {Calibration} and {Selective}
  {Escalation}, September 2026.
\newblock URL \url{https://arxiv.org/abs/2609.33843}.
\newblock arXiv:2609.33843 [cs.AI].

\bibitem[Platt(1999)]{platt_probabilistic_1999}
John~C. Platt.
\newblock Probabilistic outputs for support vector machines and comparisons to
  regularized likelihood methods.
\newblock In Alexander~J. Smola, Peter Bartlett, Bernhard Schölkopf, and Dale
  Schuurmans, editors, \emph{Advances in {Large} {Margin} {Classifiers}}, pages
  61--74. MIT Press, Cambridge, MA, 1999.
\newblock Book imprint year is 2000; the chapter is commonly cited as 1999.

\bibitem[Rafe and Das(2026)]{rafe_benchmarking_2026}
Amir Rafe and Subasish Das.
\newblock Benchmarking {System} {One} decision models against trained
  classifiers and language models for automated decision gates, September 2026.
\newblock URL \url{https://arxiv.org/abs/2610.00346}.
\newblock arXiv:2610.00346 [cs.LG].

\bibitem[Ravichander et~al.(2019)Ravichander, Black, Wilson, Norton, and
  Sadeh]{ravichander_question_2019}
Abhilasha Ravichander, Alan~W Black, Shomir Wilson, Thomas Norton, and Norman
  Sadeh.
\newblock Question {Answering} for {Privacy} {Policies}: {Combining}
  {Computational} and {Legal} {Perspectives}, November 2019.
\newblock URL \url{https://arxiv.org/abs/1911.00841}.
\newblock arXiv:1911.00841 [cs.CL].

\bibitem[Shah et~al.(2025)Shah, Sukhani, Pardawala, Budideti, Bhadani, Gopal,
  Somani, Routu, Galarnyk, Lee, Hiray, Ravichandran, Kim, Aluru, Zhang,
  Jaskowski, Guda, Tarte, Ye, Gosden, Yuh, Chava, Chava, Kelly, Chiang, Mittal,
  and Chava]{shah_words_2025}
Agam Shah, Siddhant Sukhani, Huzaifa Pardawala, Saketh Budideti, Riya Bhadani,
  Rudra Gopal, Siddhartha Somani, Rutwik Routu, Michael Galarnyk, Soungmin Lee,
  Arnav Hiray, Akshar Ravichandran, Eric Kim, Pranav Aluru, Joshua Zhang,
  Sebastian Jaskowski, Veer Guda, Meghaj Tarte, Liqin Ye, Spencer Gosden,
  Rachel Yuh, Sloka Chava, Sahasra Chava, Dylan~Patrick Kelly, Aiden Chiang,
  Harsit Mittal, and Sudheer Chava.
\newblock Words {That} {Unite} {The} {World}: {A} {Unified} {Framework} for
  {Deciphering} {Central} {Bank} {Communications} {Globally}, May 2025.
\newblock URL \url{https://arxiv.org/abs/2505.17048}.
\newblock arXiv:2505.17048 [cs.CL].

\bibitem[Shankaranarayana et~al.(2026)Shankaranarayana, Runje, and
  Jannink]{shankaranarayana_beyond_2026}
Sharath~M Shankaranarayana, Davor Runje, and Jan Jannink.
\newblock Beyond {Answer} {Confidence}: {A} {Controlled} {Audit} of
  {Self}-{Knowledge} in a {Black}-{Box} {Decision} {Model}, October 2026.
\newblock URL \url{https://arxiv.org/abs/2610.01006}.
\newblock arXiv:2610.01006 [cs.AI].

\bibitem[Solka(2026)]{solka_decisionbench_2026}
Stephen Solka.
\newblock {DecisionBench}, September 2026.
\newblock URL \url{https://github.com/Hanno-Labs/decision-bench}.

\bibitem[Sun et~al.(2022)Sun, Li, Pergola, Wallace, John, Greene, Kim, and
  He]{sun_phee_2022}
Zhaoyue Sun, Jiazheng Li, Gabriele Pergola, Byron~C. Wallace, Bino John, Nigel
  Greene, Joseph Kim, and Yulan He.
\newblock {PHEE}: {A} {Dataset} for {Pharmacovigilance} {Event} {Extraction}
  from {Text}, October 2022.
\newblock URL \url{https://arxiv.org/abs/2210.12560}.
\newblock arXiv:2210.12560 [cs.CL].

\bibitem[{SynACK}(2026{\natexlab{a}})]{synack_synack_2026}
{SynACK}.
\newblock {SynACK} {Decide} {26B}-{A4B}, October 2026{\natexlab{a}}.
\newblock URL \url{https://huggingface.co/SkyPanther/synack-decide-26b-a4b}.

\bibitem[{SynACK}(2026{\natexlab{b}})]{synack_teaching_2026}
{SynACK}.
\newblock Teaching a {Small} {Model} to {Decide}, October 2026{\natexlab{b}}.
\newblock URL \url{https://syn-ack.ai/posts/teaching-a-small-model-to-decide}.

\bibitem[Tang and Zheng(2026)]{tang_typed_2026}
Lijuan Tang and Yuemeng Zheng.
\newblock Typed {Decision} {Models}: {An} {Early} {Evidence} {Audit} and
  {Evaluation} {Checklist}, September 2026.
\newblock URL \url{https://arxiv.org/abs/2609.32160}.
\newblock arXiv:2609.32160 [cs.CL].

\bibitem[{U.S. Food and Drug
  Administration}(2026)]{us_food_and_drug_administration_openfda_2026}
{U.S. Food and Drug Administration}.
\newblock {openFDA} enforcement reports, 2026.
\newblock URL \url{https://open.fda.gov/}.

\bibitem[{Vantage}(2026)]{vantage_p4de24xlarge_2026}
{Vantage}.
\newblock p4de.24xlarge pricing and specs, 2026.
\newblock URL \url{https://instances.vantage.sh/aws/ec2/p4de.24xlarge}.

\bibitem[Wilson(1927)]{wilson_probable_1927}
Edwin~B. Wilson.
\newblock Probable {Inference}, the {Law} of {Succession}, and {Statistical}
  {Inference}.
\newblock \emph{Journal of the American Statistical Association}, 22\penalty0
  (158):\penalty0 209--212, June 1927.
\newblock \doi{10.1080/01621459.1927.10502953}.
\newblock URL \url{https://doi.org/10.1080/01621459.1927.10502953}.

\bibitem[Wilson et~al.(2016)Wilson, Schaub, Dara, Liu, Cherivirala,
  Giovanni~Leon, Schaarup~Andersen, Zimmeck, Sathyendra, Russell, B.~Norton,
  Hovy, Reidenberg, and Sadeh]{wilson_creation_2016}
Shomir Wilson, Florian Schaub, Aswarth~Abhilash Dara, Frederick Liu, Sushain
  Cherivirala, Pedro Giovanni~Leon, Mads Schaarup~Andersen, Sebastian Zimmeck,
  Kanthashree~Mysore Sathyendra, N.~Cameron Russell, Thomas B.~Norton, Eduard
  Hovy, Joel Reidenberg, and Norman Sadeh.
\newblock The {Creation} and {Analysis} of a {Website} {Privacy} {Policy}
  {Corpus}.
\newblock In \emph{Proceedings of the 54th {Annual} {Meeting} of the
  {Association} for {Computational} {Linguistics} ({Volume} 1: {Long}
  {Papers})}, pages 1330--1340, 2016.
\newblock \doi{10.18653/v1/p16-1126}.
\newblock URL \url{https://doi.org/10.18653/v1/p16-1126}.

\bibitem[Wu and Lim(2026)]{wu_decision_2026}
Tiantong Wu and Wei Yang~Bryan Lim.
\newblock Decision {Hijacking}: {Prompt} {Injection} {Attacks} on {Jev}'s
  {Typed} {Probabilistic} {Decisions}, September 2026.
\newblock URL \url{https://arxiv.org/abs/2609.28613}.
\newblock arXiv:2609.28613 [cs.CR].

\bibitem[Zhang et~al.(2026)Zhang, Chen, Xie, Zhou, Peng, Fan, Ji, Zheng, Shan,
  Yu, Liu, Chen, Nakov, and He]{zhang_same_2026}
Fan Zhang, Yankai Chen, Zhuohan Xie, Yixi Zhou, Sijia Peng, Lei Fan, Xinhua Ji,
  Cunyuan Zheng, Huangyong Shan, Philip~S. Yu, Xue Liu, Yu~Chen, Preslav Nakov,
  and Songwei He.
\newblock Same {Scores}, {Different} {Decisions}: {Evaluating} {JEV} and
  {Language} {Models} for {Legal} {Document} {Understanding}, September 2026.
\newblock URL \url{https://arxiv.org/abs/2609.27678}.
\newblock arXiv:2609.27678 [cs.CL].

\bibitem[Zimmeck et~al.(2019)Zimmeck, Story, Smullen, Ravichander, Wang,
  Reidenberg, Cameron~Russell, and Sadeh]{zimmeck_maps_2019}
Sebastian Zimmeck, Peter Story, Daniel Smullen, Abhilasha Ravichander, Ziqi
  Wang, Joel Reidenberg, N.~Cameron~Russell, and Norman Sadeh.
\newblock {MAPS}: {Scaling} {Privacy} {Compliance} {Analysis} to a {Million}
  {Apps}.
\newblock \emph{Proceedings on Privacy Enhancing Technologies}, 2019\penalty0
  (3):\penalty0 66--86, July 2019.
\newblock \doi{10.2478/popets-2019-0037}.
\newblock URL \url{https://doi.org/10.2478/popets-2019-0037}.

\end{thebibliography}
\end{document}